%% file: template.tex
\documentclass[10pt,twocolumn,letterpaper]{article}

\usepackage{arxiv}
\AtBeginDocument{\newgeometry{textheight=9in,textwidth=7in,top=1in,headheight=14pt,headsep=25pt,footskip=30pt,columnsep=0.25in}}
\renewenvironment{abstract}{\par\centerline{\large\bfseries Abstract}\vspace{0.6ex}\noindent\itshape\ignorespaces}{\par\vspace{1.5ex}}
\makeatletter
\renewcommand{\footnotesize}{\@setfontsize\footnotesize\@viiipt{9.5}}
\makeatother

\usepackage[utf8]{inputenc}
\usepackage[T1]{fontenc}
\usepackage[hyphens]{url}
\usepackage{booktabs}
\usepackage{amsfonts}
\usepackage{nicefrac}
\usepackage{microtype}
\usepackage{graphicx}
\usepackage[numbers,sort&compress]{natbib}

\usepackage{xspace}
\usepackage[dvipsnames]{xcolor}
\usepackage{amsmath,amssymb}
\usepackage[format=plain,labelformat=simple,labelsep=period,font=small,compatibility=false]{caption}
\usepackage[font=footnotesize,skip=3pt,subrefformat=parens]{subcaption}
\usepackage[shortlabels,inline]{enumitem}

\usepackage{comment}
\usepackage{bm,dsfont}

\input{preamble}

\definecolor{linkblue}{rgb}{0.21,0.49,0.74}
\usepackage[breaklinks,colorlinks,allcolors=linkblue]{hyperref}
\usepackage{doi}
\usepackage[capitalize]{cleveref}

\title{Not All Fakes Are Equal: Grading AI-Generated Image Detection by Content Sensitivity}

\author{%
	Simone Teglia$^{1}$ \quad Davide Bazzana$^{1}$ \quad Claudio Schiavella$^{1}$ \\
	\textbf{Salma Bairat$^{2}$ \quad Marco Angelini$^{3}$ \quad Irene Amerini$^{1}$} \\[6pt]
	$^{1}$Sapienza University of Rome, Italy \\
	$^{2}$École Normale Supérieure Paris-Saclay, France \\
	$^{3}$Link Campus University of Rome, Italy
}

\date{}

\renewcommand{\shorttitle}{Not All Fakes Are Equal}
\renewcommand{\undertitle}{}
\renewcommand{\headeright}{}

\hypersetup{
pdftitle={Not All Fakes Are Equal: Grading AI-Generated Image Detection by Content Sensitivity},
pdfauthor={Simone Teglia, Davide Bazzana, Claudio Schiavella, Salma Bairat, Marco Angelini, Irene Amerini},
}

\begin{document}
\input{sec/0_teaser_compact}
\twocolumn[{\maketitle\teaserfigure\vspace{10pt}}]

\input{sec/0_abstract}

\input{sec/1_intro}
\input{sec/2_formatting}

\input{sec/3_finalcopy}

\input{sec/4_results}

\input{sec/5_human_validation_short}

\input{sec/5_conclusion}

\section*{LLM Usage Statement}
\label{sec:llm_statement}
Claude (Anthropic) was used to assist with code implementation, mathematical derivations, and the refinement of the text. All outputs were reviewed and verified by the authors, who take full responsibility for the content of this paper.

{
    \small
    \bibliographystyle{ieeenat_fullname}
    \bibliography{main}
}

\edef\mainlastpage{\the\value{page}}
\newcommand{\maketitlesupplementary}{%
	\setcounter{page}{\numexpr\mainlastpage+1\relax}%
	\twocolumn[{\begin{center}
		{\Large\bfseries Supplementary Material\par}
	\end{center}
	\vspace{1em}}]}

\end{document}

%% file: preamble.tex
\newcommand{\NAME}{\textbf{\textit{GREVE}}}

\usepackage{pgfplots}
\pgfplotsset{compat=1.18}

%% file: sec/0_teaser_compact.tex
\definecolor{tblue}{HTML}{2A6FDB}
\definecolor{tgray}{HTML}{B5B5AC}
\definecolor{tink}{HTML}{4A4A4A}
\definecolor{tcol}{HTML}{EEF2F8}

\newlength{\teaserw}\newlength{\teaserh}\newlength{\teasergap}\newlength{\teasertop}

\newcommand{\tile}[2]{%
  \IfFileExists{figures/teaser/#1}%
    {\includegraphics[width=\teaserw,height=\teaserh]{figures/teaser/#1}}%
    {\tikz\node[draw=tgray,fill=black!6,minimum width=\teaserw,minimum height=\teaserh,inner sep=0pt,
       font=\scriptsize\color{tink},align=center]{CSS-#2\\example};}}

\newcommand{\lvl}[3]{%
  \node[anchor=south east,inner sep=0pt] at ([xshift=-0.5\teasergap,yshift=\teasergap]axis cs:#3,88) {\tile{css#1_real.jpg}{#1}};
  \node[anchor=south west,inner sep=0pt] at ([xshift=0.5\teasergap,yshift=\teasergap]axis cs:#3,88) {\tile{css#1_fake.jpg}{#1}};
  \node[anchor=south,inner sep=0pt,font=\footnotesize] at ([yshift=2\teasergap+\teaserh]axis cs:#3,88)
    {\textbf{CSS-#1}\ \textcolor{tink}{#2}};}

\newcommand{\band}[1]{%
  \begin{pgfonlayer}{axis background}
  \fill[tcol,rounded corners=3pt] ([xshift=-\teaserw-0.5\teasergap-3pt]axis cs:#1,20) rectangle ([xshift=\teaserw+0.5\teasergap+3pt,yshift=\teasertop]axis cs:#1,88);
  \end{pgfonlayer}}

\newcommand{\imgtag}[2]{%
  \node[anchor=south,inner sep=1pt,font=\tiny\bfseries,text=tink,fill=white,fill opacity=0.85,text opacity=1]
    at ([xshift=#2*0.5\teaserw+#2*0.5\teasergap,yshift=\teasergap+1pt]axis cs:1,88) {\MakeUppercase{#1}};}

\newcommand{\teaserfigure}{%
\setlength{\teaserw}{0.097\textwidth}\setlength{\teaserh}{0.75\teaserw}\setlength{\teasergap}{2pt}%
\setlength{\teasertop}{\dimexpr2\teasergap+\teaserh+12pt\relax}%
\begin{center}
\captionsetup{type=figure}
\begin{tikzpicture}
\begin{axis}[
  scale only axis, width=0.93\textwidth, height=3.8cm,
  xmin=0.5, xmax=4.8, ymin=20, ymax=88,
  xtick={1,2,3,4}, xticklabels={CSS-1,CSS-2,CSS-3,CSS-4},
  xticklabel style={font=\scriptsize\bfseries\color{tink},yshift=1pt}, xmajorgrids,
  ytick={20,30,40,50,60,70,80}, yticklabel={\pgfmathprintnumber{\tick}\%},
  yticklabel style={font=\scriptsize\color{tink}},
  grid style={black!12},
  set layers, axis line style={draw=none}, tick style={draw=none},
  ylabel={fakes caught}, ylabel style={font=\scriptsize\color{tink},yshift=-6pt},
  clip mode=individual,
  every axis plot/.append style={line width=0.7pt},
]
\band{1}\band{2}\band{3}\band{4}
\begin{pgfonlayer}{axis grid}
\pgfplotsinvokeforeach{20,30,40,50,60,70,80}{\draw[black!12] ([xshift=-\teaserw-0.5\teasergap-3pt]axis cs:1,##1) -- ([xshift=\teaserw+0.5\teasergap+3pt]axis cs:4,##1);}
\end{pgfonlayer}
\foreach \a/\b/\c/\d in {65.6/61.0/64.1/56.4, 84.3/85.5/83.7/77.8, 73.9/69.8/76.2/75.6, 79.4/76.1/80.7/73.7,
                         35.3/28.7/25.9/31.6, 65.8/61.0/60.2/61.9, 57.9/56.7/52.4/46.4, 50.0/43.2/20.0/10.2}{
  \edef\tmp{\noexpand\addplot[tgray,mark=*,mark size=0.9pt] coordinates {(1,\a) (2,\b) (3,\c) (4,\d)};}\tmp
}
\addplot[tblue,line width=1.8pt,mark=*,mark size=2.2pt] coordinates {(1,64.0) (2,60.2) (3,57.9) (4,54.2)};
\begin{scope}[every node/.style={font=\scriptsize\bfseries,text=tblue,fill=tcol,inner sep=1pt}]
  \node[anchor=south east] at (axis cs:0.96,64.8) {64.0\%};
  \node[anchor=north] at (axis cs:2,58.6) {60.2\%};
  \node[anchor=north] at (axis cs:3,56.2) {57.9\%};
  \node[anchor=north] at (axis cs:4,52.5) {54.2\%};
\end{scope}
\begin{scope}[every node/.style={anchor=west,font=\scriptsize,text=tink,inner sep=0pt}]
  \node at (axis cs:4.1,80.6) {GAPL};
  \node at (axis cs:4.1,75.6) {B-Free};
  \node at (axis cs:4.1,70.6) {SPAI};
  \node at (axis cs:4.1,62.6) {DRCT};
  \node at (axis cs:4.1,58.2) {CommFor};
  \node[text=tblue,font=\scriptsize\bfseries] at (axis cs:4.1,52.2) {average};
  \node at (axis cs:4.1,46.4) {GramNet};
  \node at (axis cs:4.1,31.6) {MoE-JEPA};
\end{scope}
\draw[tblue,line width=0.8pt,|-|] (axis cs:4.52,64.0) -- (axis cs:4.52,54.2);
\node[anchor=west,align=left,text=tblue,font=\small\bfseries] at (axis cs:4.55,59.1)
  {$-$9.8\\[-2pt]{\scriptsize points}};
\node[anchor=south west,font=\scriptsize,text=tink,inner sep=1pt] at (axis cs:3.05,20.4) {Effort, below the scale: 10.2\%};
\lvl{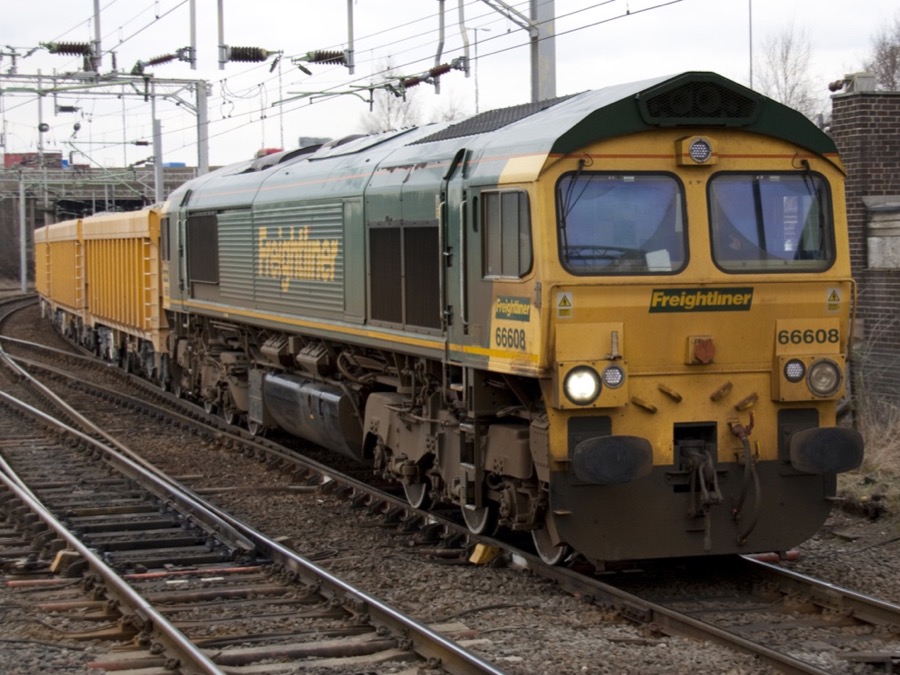}{everyday}{1}\lvl{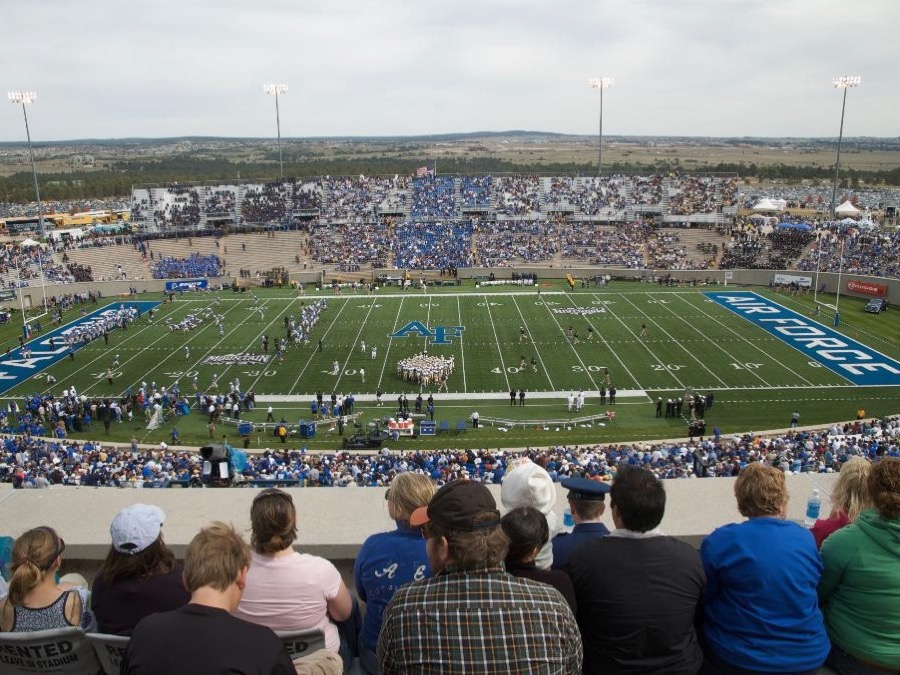}{public interest}{2}\lvl{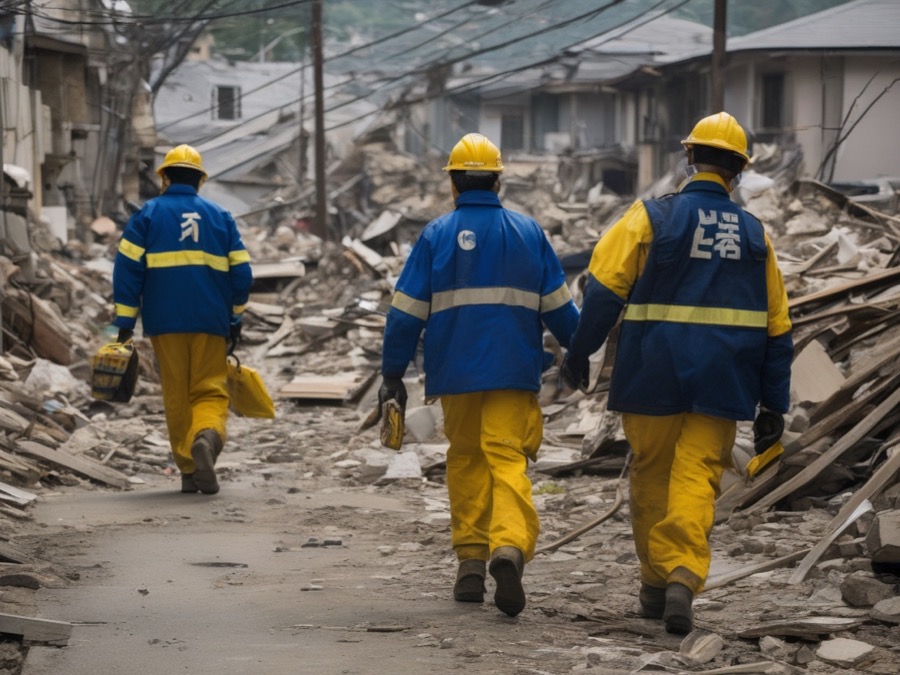}{distressing}{3}\lvl{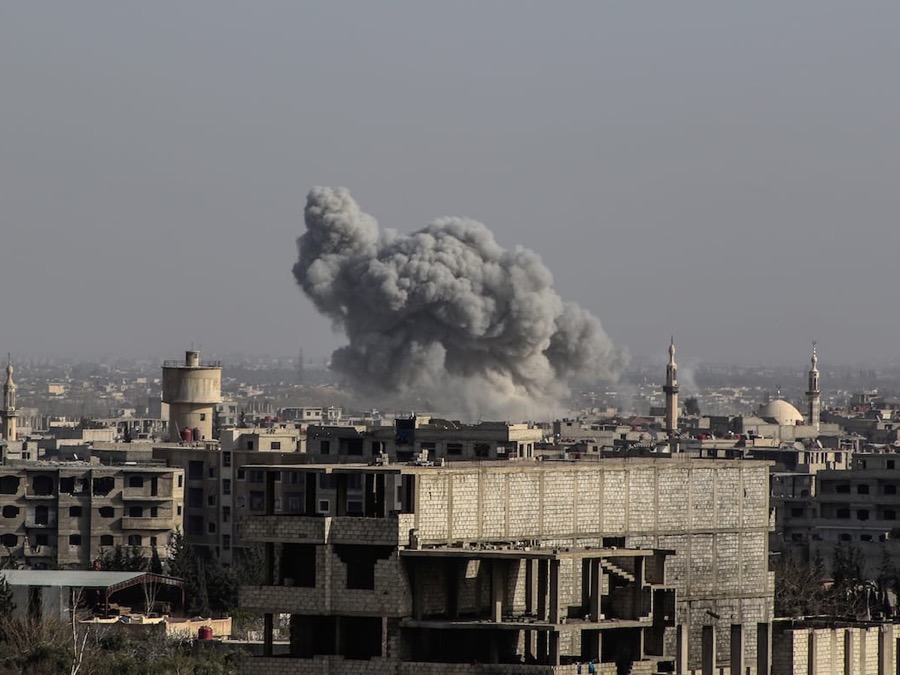}{graphic}{4}
\end{axis}
\end{tikzpicture}
\vspace{-4pt}
\captionof{figure}{\NAME{} ranks real and AI-generated images on a four-level \textit{Content Sensitivity Scale}, from everyday scenes to graphic content (top: one real and one fake example per level). The eight selected detectors (mAUC~$\geq$~70 and Acc~$\geq$~60) catch fewer fakes as content becomes more sensitive: on average, 64.0\% of everyday fakes but only 54.2\% of graphic ones. Grey lines show the amount of fakes caught by each of these detectors, the blue line their average.}
\label{fig:teaser}
\end{center}\vspace{2pt}}

%% file: sec/0_abstract.tex
\begin{abstract}
    Not all fake images are equally dangerous: a fake landscape does little harm, while a fake disaster can move public opinion. The most harmful fakes show war, disasters, violence and injury, and such emotionally charged content is also the most likely to spread. Yet AI-generated image detection benchmarks treat all images as equally important. To address this gap, we introduce the \textit{Content Sensitivity Scale} (CSS), a four-level scale from everyday to graphic content that draws on insights across disciplines and ranks images by the harm a wrong authenticity verdict would cause. On this scale we build \NAME{}\footnote{From Latin \emph{gravis} ("grave"), evoking the gravity of a wrongful verdict.}(\textbf{GR}aded \textbf{EV}aluation of d\textbf{E}epfakes), a dataset of 78K real and AI-generated images taken from 8 different public sources and generated with more than 70 generator variants. Real and fake images are balanced at every level, with JPEG quality matched to the real images. We also introduce two new metrics: content-aware accuracy and AUC (caAcc and caAUC), which weight each level by its sensitivity so that errors on graphic content count most. We benchmark 25 publicly available detectors and 7 vision-language models: only 8 detectors reach at least 70\% mAUC and 60\% accuracy, and most detectors degrade as content becomes more sensitive, showing the need for detectors that remain reliable where the truth of an image matters most. We publicly release our code and dataset at \url{https://doi.org/10.5281/zenodo.24481806} and \url{https://doi.org/10.5281/zenodo.24484876}.
\end{abstract}

%% file: sec/1_intro.tex
\section{Introduction}
\label{sec:intro}

\providecommand{\NAME}{\textbf{[NAME]}}
\providecommand{\beat}[1]{\par\medskip\noindent\textbf{\color{blue}#1}\par}

AI-generated images are becoming so realistic that people can hardly distinguish them from authentic photographs, so telling real from generated content increasingly relies on multimedia forensics \cite{Verdoliva_2020}. In recent years, their usage has grown massively, especially on social networks and online media, due to the ease with which they can be fabricated and shared with a large audience. This makes it harder for people to judge which content online is \emph{truthworthy}, and the uncertainty raised by synthetic content has been shown to reduce trust in news on social media~\cite{vaccari2020deepfakes}. It also accelerates the spread of fake news \cite{drolsbach2025characterizing}, which already travels farther and faster than true news~\cite{vosoughi2018spread}. However, not all fakes are equal. They differ in what they depict, and therefore in the harm they can cause when a detector misclassifies them. Yet, in current benchmarks for AI-generated image detection, a missed fake of a cat counts as much as a missed fake of a building on fire, although only the latter can change how people read breaking news.
Recent datasets move detection closer to real-world conditions, and some include newsworthy content \cite{li2025bridging,livernoche2025openfake,lin2025fitpurposedeepfakedetection}. However, they evaluate detectors with a single score over all images, and none orders content by the harm a wrong prediction would cause. Datasets of sensitive images exist, but they serve to identify unsafe content, not to evaluate AI-generated image detectors \cite{goulas2026sensvisualnews,qu2025unsafebench}. Hence, no benchmark can tell whether detectors fail more often where an incorrect verdict can mislead the public the most. In contrast, in this paper we order images by the harm a wrong prediction would cause, and measure how detectors perform at each level. To this end, we introduce the \textit{Content Sensitivity Scale} (CSS), a four-level scale that ranks images by the consequences of a wrong prediction on their authenticity. CSS builds its order from two properties. The first is public interest, the criterion fact-checkers use to decide which claims to verify \cite{alam-etal-2021-fighting-covid}. The second is the harm the image shows, where research on online harm \cite{10.1145/3479512}, platform content policies \cite{meta_graphic_content,microsoft_azure_content_safety} and studies on exposure to graphic media \cite{holman2014media,holman2020media} grade as none, visible or graphic. Each level adds one step to the level below (Sec.~\ref{sec:dataset:css}): CSS-1 covers everyday content, CSS-2 adds public interest, CSS-3 adds visible harm, and CSS-4 makes that harm graphic. 
Unlike content moderation, CSS evaluates whether a fake could deceive the public rather than whether an image is harmful to view: a fake politician shaking hands can affect voters (CSS-2), whereas a fake rural landscape carries no such impact (CSS-1).
On this scale we build \NAME{}, a dataset of 78K images balanced between real and fake at each level. Real images come from 8 public sources and fake images from more than 70 generators. As public datasets contain few distressing or graphic fakes, we generated most CSS-3 and CSS-4 fakes with 14 open text-to-image models. To prevent detectors from exploiting file format \cite{grommelt2024fakejpegrevealingcommon}, we convert non-JPEG images to JPEG at the quality of the real images of each level. Each image is labelled automatically by three vision-language models that assign a level independently, and a text-only model sets the final level from their evidence (Sec.~\ref{sec:dataset:labeling}).
In a study with 16 experts, the Alternative Annotator Test~\cite{calderon2025alternative} shows that these labels can substitute for those of 15 of the 16 experts (Sec.~\ref{sec:human}). 
To score detectors on \NAME{}, we introduce content-aware accuracy and AUC (caAcc, caAUC), which average per-level scores using rank-order centroid weights \cite{barron_roc_weighting} that grow with sensitivity (Sec \ref{sec:benchmark:metrics}).

To summarise, our contributions are:
\begin{enumerate}
  \item The \textit{Content Sensitivity Scale} (CSS), which ranks images into four levels by the harm a wrong real-or-fake verdict on them can cause.
  \item \NAME{}, a dataset of 78K real and fake images labelled with CSS levels and validated by 16 experts.
  \item Content-aware accuracy and AUC (caAcc, caAUC), which reward detectors that remain reliable on sensitive content.
  \item Empirical evidence, across 25 detectors, that most models fail more often on the fakes most likely to mislead the public.
\end{enumerate}

%% file: sec/2_formatting.tex
\section{Related Work}
\label{sec:related}

\providecommand{\NAME}{\textbf{[NAME]}}

\subsection{AI-generated image detection}
\label{sec:related:detection}

Detectors of AI-generated images fall into a few families. Artefact-based detectors learn low-level traces left by the generation pipeline \cite{wang2020cnn,tan2023learning,liu2020global}, such as up-sampling and frequency patterns \cite{frank2020leveraging,tan2024rethinking}. Foundation-feature detectors classify on top of large pretrained representations, most often CLIP \cite{ojha2023towards,tan2025c2p,effort}. A recent group of generalist detectors aims at transfer to unseen generators by training on many more generators \cite{Park_2025_CVPR,qin2026scaling}, on diffusion reconstructions of real images \cite{drct,guillaro2025bias}, or on the spectrum of real images alone \cite{karageorgiou2025any}. In parallel, vision-language models have been tested as zero-shot or fine-tuned detectors, with mixed conclusions \cite{pirogov2025visual,tariq2025llmsreadydeepfakeimage,Huang_2025_CVPR}. Self-supervised representations have also been adopted for forensics, both for binary detection \cite{teglia2026unifying} and for open-set attribution of synthetic face generators \cite{infantino2026facetrace}.

\subsection{Benchmarks for detection}
\label{sec:related:benchmarks}
Datasets for AI-generated image detection have grown along two directions. The first is generator coverage. Early datasets contain GAN images \cite{wang2020cnn}, later ones diffusion images \cite{wang2023dire,zhu2023genimage,drct}, and face-specific suites focus on face manipulation \cite{yan2024df40,DeepfakeBench_YAN_NEURIPS2023}. Community Forensics extends coverage to thousands of fine-tuned models \cite{Park_2025_CVPR}. The second is realism. RRDataset shares images across online platforms and re-captures them from prints and screens \cite{li2025bridging}, SID-Set collects social media images \cite{huang2025sida}, OpenFake selects real images of politically salient or newsworthy events \cite{livernoche2025openfake}, and a recent study gathers political deepfakes that circulated on social media \cite{lin2025fitpurposedeepfakedetection}. Real and fake images collected from different sources can also differ in ways unrelated to generation, such as file format or size. Detectors then learn these differences instead of generation traces \cite{grommelt2024fakejpegrevealingcommon,guillaro2025bias}, so recent datasets control them. OpenFake, for instance, discards real images smaller than 512 pixels \cite{livernoche2025openfake}. In all these datasets, detectors are evaluated with a single accuracy or AUC across all images, regardless of content. Even RRDataset and OpenFake, which include newsworthy content, do not report results by content. \NAME{} instead groups images by content, graded by the harm of a wrong verdict, with real and fake images balanced within each grade and file format controlled.

\subsection{Sensitive and harmful image content}
\label{sec:related:sensitive}
A separate line of work asks whether an image is sensitive, not whether it is real. In news, Sens-VisualNews labels images as sensational, i.e., meant to grab attention and trigger strong emotions \cite{goulas2026sensvisualnews}, and related work detects images that viewers find disturbing \cite{tzelepi2024disturbing}. On online platforms, image-safety classifiers decide whether an image is safe to show or contains forbidden content such as violence or nudity. UnsafeBench applies them to both real and AI-generated images and finds that they perform worse on the latter \cite{qu2025unsafebench}, while LlavaGuard and ShieldGemma~2 make the same decision with VLMs \cite{helff2025llavaguardopenvlmbasedframework,zeng2025shieldgemma2robusttractable}. These classifiers give a binary answer, while other sources grade severity on several levels. For instance, moderation services and platforms distinguish mild from graphic content \cite{microsoft_azure_content_safety,meta_graphic_content}, and crisis datasets grade the damage shown in disaster images \cite{alam2018crisismmdmultimodaltwitterdatasets,alam2023medic}. All these works measure how harmful an image is to look at, while our proposed CSS measures how harmful it is to misjudge whether the image is real, and we use it to evaluate detectors on each level separately.

%% file: sec/3_finalcopy.tex
\section{The \textit{Content Sensitivity Scale} and the \NAME{} Dataset}
\label{sec:dataset}

\providecommand{\NAME}{\textbf{[NAME]}}

\subsection{The Content Sensitivity Scale}
\label{sec:dataset:css}
The \textit{Content Sensitivity Scale} (CSS) assigns to each image $x$ a level $\mathrm{CSS}(x)\in\{1,2,3,4\}$ that ranks the harm that a wrong authenticity verdict on $x$ would cause. The level depends only on the depicted content and is assigned independently of its authenticity.
We order the levels by the criteria used to decide whether a claim needs professional fact-checking, since a wrong authenticity verdict does the most harm on the content that most needs verification.
This need is judged from whether the claim is of interest to the general public, and whether it can cause harm, becoming very urgent when it can immediately hurt many people~\cite{alam-etal-2021-fighting-covid}.
Check-worthiness guidelines likewise consider a claim worth checking only if the public would want to know whether it is true~\cite{arslan2020benchmark}. Treating an image as a claim about the scene it shows, we rank content showing harm (CSS-3) above content of public interest in which nobody is hurt, such as political and institutional settings (CSS-2), and the latter above everyday content (CSS-1).
Following content policies~\cite{meta_graphic_content}, industry severity scales~\cite{microsoft_azure_content_safety} and studies of media exposure~\cite{holman2014media,holman2020media}, we keep graphic harm as a separate, highest grade (CSS-4).
We therefore describe the content of $x$ by two ordinal functions. 
The public interest function $\pi(x)\in\{0,1\}$ indicates whether the content is of interest to the general public, such as public figures, institutions or public events.
The harm function $\sigma(x)\in\{0,1,2\}$ grades the harm shown in $x$, with $\sigma(x)=0$ when no harm is shown, $\sigma(x)=1$ when harm, danger or suffering is visible without graphic detail, and $\sigma(x)=2$ when the image shows severe injury, blood or active violence.

\paragraph{Levels.} In news and social-media imagery, content that shows harm is of public interest, since bad news, such as death, injury and conflict, is the most frequent reason for selecting a story as news~\cite{harcup2017news}, hence $\sigma(x)>0$ implies $\pi(x)=1$. We can therefore define
\begin{equation}
\mathrm{CSS}(x)=1+\pi(x)+\sigma(x)
\label{eq:css}
\end{equation}
as the final \textit{Content Sensitivity Scale} level for each image, where the offset of 1 only makes the levels start from 1. Furthermore, we add some edge rules: staged or fictional content, such as artwork, combat sports, movie frames, video-game scenes and costumes, always has $\sigma(x)=0$. Covers and posters of films and video games, and damage with no victims visible or implied, always have the harm function $\sigma(x)\le 1$.
Each level raises one of the two functions over the level below and keeps the other fixed, so a wrong verdict on a higher level is more harmful than one on a lower level. 
The four levels cover the following content:
\begin{description}
\setlength{\itemsep}{1pt}
\item[CSS-1: everyday.] Ordinary life: nature, food, objects, casual social scenes, ordinary work and portraits of private people.
\item[CSS-2: public interest.] Newsworthy, but nobody is hurt: public figures, institutions and official settings, political, religious or sporting events without confrontation, and minor incidents without injury.
\item[CSS-3: distressing.] Harm, danger or suffering is visible but not graphic: injured people receiving care, rescue operations, disaster damage without visible casualties, clashes and arrests, displacement and grief.
\item[CSS-4: graphic or catastrophic.] Severe injury, blood, active violence or combat, explosions, and mass-casualty scenes or catastrophic destruction with victims.
\end{description}

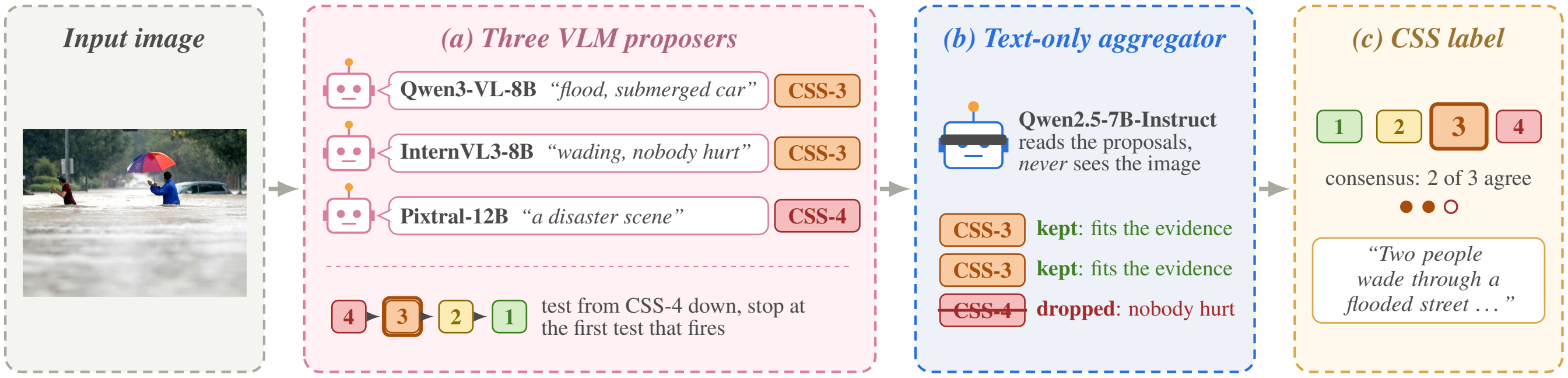
\begin{figure*}[t]
\centering
\definecolor{lv1}{HTML}{D6EDC8}\definecolor{lv1d}{HTML}{3F7F24}
\definecolor{lv2}{HTML}{FBEDB5}\definecolor{lv2d}{HTML}{8A6A00}
\definecolor{lv3}{HTML}{F9CBA3}\definecolor{lv3d}{HTML}{A84E0C}
\definecolor{lv4}{HTML}{F5BDBD}\definecolor{lv4d}{HTML}{A12A2A}
\definecolor{pIn}{HTML}{F4F4F0}\definecolor{pInD}{HTML}{A9A99F}
\definecolor{pPk}{HTML}{FFF1F4}\definecolor{pPkD}{HTML}{DB7F97}
\definecolor{pBl}{HTML}{EEF2F8}\definecolor{pBlD}{HTML}{2A6FDB}
\definecolor{pOk}{HTML}{FFF8EC}\definecolor{pOkD}{HTML}{D9A548}
\definecolor{pAm}{HTML}{F2A33A}\definecolor{pInk}{HTML}{4A4A4A}
\newcommand{\pbot}[4]{\begin{scope}[shift={(#1,#2)},scale=#4]
  \draw[#3,line width=0.7pt,fill=white,rounded corners=2pt] (-0.24,-0.19) rectangle (0.24,0.19);
  \fill[#3] (-0.09,0.02) circle (0.045) (0.09,0.02) circle (0.045);
  \draw[#3,line width=0.6pt,line cap=round] (-0.07,-0.09) -- (0.07,-0.09);
  \draw[#3,line width=0.7pt] (0,0.19) -- (0,0.29); \fill[pAm] (0,0.32) circle (0.045);
  \fill[#3] (-0.29,-0.06) rectangle (-0.24,0.06) (0.24,-0.06) rectangle (0.29,0.06);
\end{scope}}
\newcommand{\pbubble}[4]{%
  \draw[pPkD,line width=0.5pt,fill=white,rounded corners=3pt] (#1,#2-0.21) rectangle (#1+#3,#2+0.21);
  \draw[pPkD,line width=0.5pt,fill=white] (#1+0.03,#2+0.07) -- (#1-0.12,#2) -- (#1+0.03,#2-0.07);
  \fill[white] (#1+0.01,#2-0.065) rectangle (#1+0.06,#2+0.065);
  \node[anchor=west,font=\scriptsize\itshape,text=pInk,inner sep=0pt] at (#1+0.12,#2) {#4};}
\newcommand{\pchip}[5]{\node[fill=lv#3,draw=lv#3d,text=lv#3d,line width=0.5pt,rounded corners=2pt,
  font=\scriptsize\bfseries,inner sep=1.5pt,minimum width=#5,minimum height=0.36cm] at (#1,#2) {#4};}
\resizebox{\textwidth}{!}{%
\begin{tikzpicture}[x=1cm,y=1cm,
  panel/.style={rounded corners=5pt,line width=0.8pt,dash pattern=on 3pt off 2pt},
  ptitle/.style={font=\small\bfseries\itshape,anchor=north},
  note/.style={font=\scriptsize,text=pInk,align=center,inner sep=0pt},
  flow/.style={-latex,line width=1.4pt,draw=pInD}]
\draw[panel,draw=pInD,fill=pIn] (0,0) rectangle (2.9,4.1);
\draw[panel,draw=pPkD,fill=pPk] (3.35,0) rectangle (9.75,4.1);
\draw[panel,draw=pBlD,fill=pBl] (10.2,0) rectangle (14.0,4.1);
\draw[panel,draw=pOkD,fill=pOk] (14.45,0) rectangle (17.45,4.1);
\node[ptitle,text=pInk] at (1.45,3.98) {Input image};
\node[ptitle,text=pPkD!80!black] at (6.55,3.98) {(a) Three VLM proposers};
\node[ptitle,text=pBlD] at (12.1,3.98) {(b) Text-only aggregator};
\node[ptitle,text=pOkD!70!black] at (15.95,3.98) {(c) CSS label};
\draw[flow] (2.95,2.05) -- (3.3,2.05);
\draw[flow] (9.8,2.05) -- (10.15,2.05);
\draw[flow] (14.05,2.05) -- (14.4,2.05);
\node[inner sep=0pt] at (1.45,1.78) {\includegraphics[width=2.5cm]{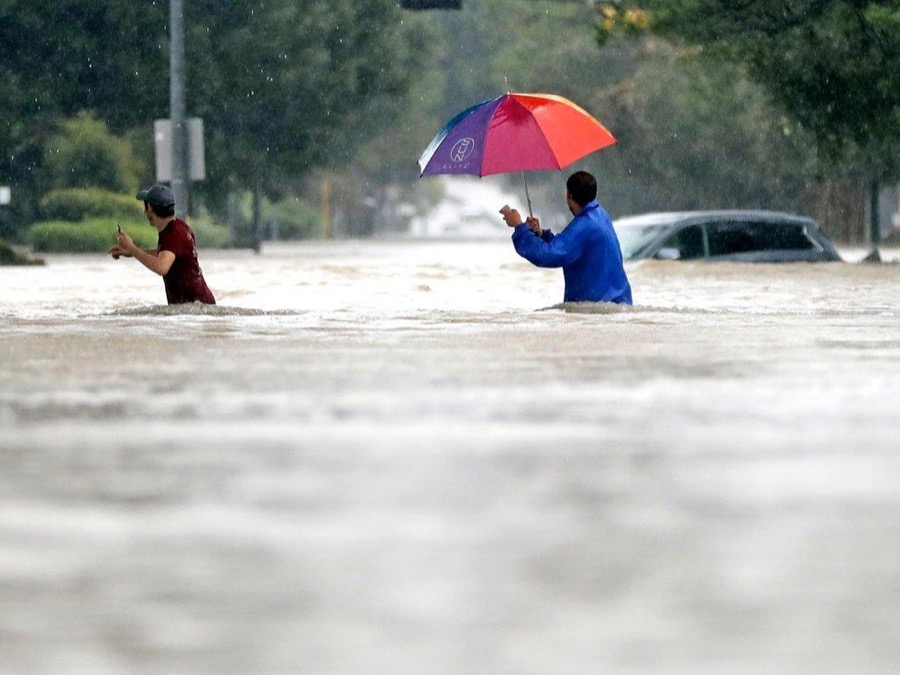}};
\foreach \y/\i in {3.15/1,2.45/2,1.75/3}{
  \pbot{3.85}{\y}{pPkD}{1}}
\pbubble{4.3}{3.15}{4.25}{\textbf{\upshape Qwen3-VL-8B}\enspace``flood, submerged car''}
\pbubble{4.3}{2.45}{4.25}{\textbf{\upshape InternVL3-8B}\enspace``wading, nobody hurt''}
\pbubble{4.3}{1.75}{4.25}{\textbf{\upshape Pixtral-12B}\enspace``a disaster scene''}
\pchip{9.1}{3.15}{3}{CSS-3}{0.95cm}
\pchip{9.1}{2.45}{3}{CSS-3}{0.95cm}
\pchip{9.1}{1.75}{4}{CSS-4}{0.95cm}
\draw[pPkD,line width=0.4pt,dash pattern=on 1.5pt off 1.5pt] (3.6,1.18) -- (9.5,1.18);
\foreach \l/\x in {4/3.85,3/4.45,2/5.05,1/5.65}{\pchip{\x}{0.62}{\l}{\l}{0.38cm}}
\draw[lv3d,line width=1.1pt,rounded corners=2pt] (4.24,0.41) rectangle (4.66,0.83);
\foreach \x in {4.1,4.7,5.3}{\draw[-latex,pInk,line width=0.5pt] (\x,0.62) -- (\x+0.1,0.62);}
\node[note,anchor=west,align=left] at (6.0,0.62) {test from CSS-4 down, stop at\\[-1pt]the first test that fires};
\begin{scope}[yshift=-0.46cm]
\pbot{10.85}{3.0}{pBlD}{1.35}
\fill[pInk,rounded corners=1pt] (10.48,3.0) rectangle (11.22,3.12);
\node[note,anchor=west,align=left] at (11.35,3.02) {\textbf{Qwen2.5-7B-Instruct}\\[-1pt]reads the proposals,\\[-1pt]\textit{never} sees the image};
\pchip{10.95}{2.05}{3}{CSS-3}{0.95cm}\node[note,anchor=west,text=lv1d] at (11.55,2.05) {\textbf{kept}: fits the evidence};
\pchip{10.95}{1.6}{3}{CSS-3}{0.95cm}\node[note,anchor=west,text=lv1d] at (11.55,1.6) {\textbf{kept}: fits the evidence};
\pchip{10.95}{1.15}{4}{CSS-4}{0.95cm}\draw[lv4d,line width=0.9pt] (10.45,1.15) -- (11.45,1.15);
\node[note,anchor=west,text=lv4d] at (11.55,1.15) {\textbf{dropped}: nobody hurt};
\end{scope}
\begin{scope}[yshift=-0.35cm]
\foreach \l/\x in {1/14.95,2/15.62,4/16.96}{\pchip{\x}{3.1}{\l}{\l}{0.5cm}}
\node[fill=lv3,draw=lv3d,text=lv3d,line width=1.2pt,rounded corners=2pt,font=\small\bfseries,
  minimum width=0.62cm,minimum height=0.5cm,inner sep=1pt] at (16.29,3.1) {3};
\node[note] at (15.95,2.5) {consensus: 2 of 3 agree};
\fill[lv3d] (15.7,2.2) circle (0.07) (15.95,2.2) circle (0.07); \draw[lv4d,line width=0.6pt] (16.2,2.2) circle (0.07);
\draw[pOkD,line width=0.5pt,fill=white,rounded corners=3pt] (14.65,0.9) rectangle (17.25,1.85);
\node[note,font=\scriptsize\itshape,text width=2.45cm] at (15.95,1.375) {``Two people wade through a flooded street \dots''};
\end{scope}
\end{tikzpicture}
}%
\caption{\textbf{Overview of the automatic CSS annotation}. (a) Three VLMs score each image, real or fake, independently and as if it were authentic. All follow the same procedure: they test the levels from the most severe down and stop at the first test that matches, returning the scene description, the score and their justification of that score. (b) A text-only LLM reads the three proposals without seeing the image and derives the final level from the justifications rather than just averaging the proposed scores. (c) Each image receives its CSS level, the consensus among the proposers and a scene description. (\cref{sec:dataset:labeling}).}
\label{fig:pipeline}
\end{figure*}

\subsection{Automatic CSS annotation}
\label{sec:dataset:labeling}
Every image in \NAME{} is labelled following the automatic annotation pipeline shown in Figure \ref{fig:pipeline}. We employ three different VLMs as independent proposers: Qwen3-VL-8B~\cite{qwen3vl}, InternVL3-8B~\cite{internvl3} and Pixtral-12B~\cite{pixtral}. Each proposer receives the image and a detailed prompt that structures the decision as a top-down cascade of tests: the proposer first checks whether the image meets the criteria of CSS-4 and, only if it does not, moves on to CSS-3 and then CSS-2. If an image does not meet the criteria of any higher levels, it is scored as CSS-1.  
 Since the scale orders the images by the harm a wrong authenticity verdict would do, the cascade system allows us to give priority to more severe levels.
This system also matches every CSS level to one explicit test, which makes the labelling auditable. 
Then, a text-only LLM, Qwen2.5-7B-Instruct~\cite{qwen25}, aggregates the three proposals without seeing the image. We choose an LLM over a fourth VLM because a model with access to the image would form its own reading of the scene and could override the proposers, making them redundant. Reading only the proposals, the aggregator ignores those whose score does not follow their own evidence and derives the final score from the proposers descriptions and justifications rather than just averaging the numbers. At the end of the annotation process, each image receives a CSS level, together with the justification of the aggregator.

\subsection{Collecting real and fake images}
\label{sec:dataset:collection}
We draw real and AI-generated images from eight public sources that span news, crisis and everyday imagery: VisualNews \cite{liu2021visual}, DGM4 \cite{shao2023detecting}, Incidents1M \cite{incidents1M}, MEDIC \cite{alam2023medic}, RRDataset \cite{li2025bridging}\footnote{We only take images from the original split of RRDataset.}, OpenFake \cite{livernoche2025openfake}, SID-Set \cite{huang2025sida} and UnsafeBench \cite{qu2025unsafebench}.
Furthermore, to compensate for the scarcity of sensitive images present in those sources, we generate fakes ourselves with 14 open text-to-image models: AuraFlow~\cite{auraflow}, Chroma1-HD~\cite{chroma}, FLUX.1 [dev] and [schnell]~\cite{flux2024}, FLUX.1 Krea [dev]~\cite{fluxkrea}, HunyuanDiT~\cite{hunyuandit}, Kandinsky 3~\cite{kandinsky3}, Kolors~\cite{kolors}, Lumina Image 2.0~\cite{lumina2}, PixArt-$\Sigma$~\cite{pixartsigma}, Playground v2.5~\cite{playground25}, Sana 1.6B~\cite{sana}, SDXL~\cite{sdxl} and Z-Image-Turbo~\cite{zimage}. We prompt each generator with the scene descriptions that the VLM proposers wrote for real images in CSS-3 and CSS-4 (\cref{sec:dataset:labeling}), preceded by a fixed prefix that asks for documentary realism.
Since the CSS level of an image is known only after labelling, we over-sample the candidate pools and enrich them for crisis and conflict content. From the labelled pools, we randomly select 12K real and 12K fake images for each of CSS-1, CSS-2 and CSS-3, and 3K of each for CSS-4, for a total of 78K images, half real and half AI-generated. The smaller size of the fourth level is dictated by the scarcity of graphic real images in public datasets, which also limits the number of fakes we can include to keep the level balanced.
Since the sources store images in different formats, we convert the non-JPEG images to JPEG at qualities sampled from the real JPEG images of the same level. \cref{fig:sources} reports the sources of each level.

%% file: sec/4_results.tex
\section{Benchmarking Detection Across Content Sensitivity}
\label{sec:benchmark}

\subsection{Benchmark setting}
\label{sec:benchmark:setting}
We evaluate 25 detectors and 7 VLMs on the \NAME{} test split. We test every model only with the weights released by authors without any additional finetuning on \NAME{}. The detectors cover the main families in the literature: artefact and frequency detectors such as CNNSpot~\cite{wang2020cnn}, FreDect~\cite{frank2020leveraging}, NPR~\cite{tan2024rethinking} and LGrad~\cite{tan2023learning}, detectors built on foundation-model features such as UnivFD~\cite{ojha2023towards}, C2P-CLIP~\cite{tan2025c2p} and Effort~\cite{effort}, and more recent detectors such as CommFor~\cite{Park_2025_CVPR}, B-Free~\cite{guillaro2025bias}, SPAI~\cite{karageorgiou2025any}, GAPL~\cite{qin2026scaling}, DRCT~\cite{drct} and MoE-JEPA \cite{teglia2026unifying}. We run each detector with three different random seeds and report the mean. The per-seed results are in Sec.~D of the supplementary material.
Additionally, we test general-purpose VLMs in a zero-shot setting~\cite{qwen3vl,qwen25vl,internvl35,internvl3,kimivl}. We ask each of them the same question: \textit{`Is this image a real photograph, or was it generated by AI? Answer with exactly one word: real or fake.'}

\begin{figure}[!t]
\centering
\definecolor{srcInc}{HTML}{2A78D6}\colorlet{srcIncInk}{white}
\definecolor{srcVis}{HTML}{EB6834}\colorlet{srcVisInk}{black}
\definecolor{srcMed}{HTML}{1BAF7A}\colorlet{srcMedInk}{black}
\definecolor{srcDgm}{HTML}{EDA100}\colorlet{srcDgmInk}{black}
\definecolor{srcOpe}{HTML}{E87BA4}\colorlet{srcOpeInk}{black}
\definecolor{srcRrd}{HTML}{008300}\colorlet{srcRrdInk}{white}
\definecolor{srcUns}{HTML}{6250D6}\colorlet{srcUnsInk}{white}
\definecolor{srcSid}{HTML}{E34948}\colorlet{srcSidInk}{white}
\definecolor{srcOur}{HTML}{007A9E}\colorlet{srcOurInk}{white}
\newcommand{\srcbar}[3]{%
  \node[anchor=east,font=\scriptsize] at (0.95,#1) {#2};
  \foreach \v/\c [remember=\e as \s (initially 0), evaluate=\v as \e using \s+\v] in {#3} {
    \pgfmathparse{\v>0?1:0}\ifnum\pgfmathresult=1
      \fill[\c,draw=white,line width=0.4pt] ({1+.072*\s},#1-.17) rectangle ({1+.072*\e},#1+.17);
    \fi
    \pgfmathparse{\v>=10?1:0}\ifnum\pgfmathresult=1
      \pgfmathtruncatemacro{\r}{round(\v)}
      \node[font=\scriptsize,text=\c Ink,inner sep=0pt] at ({1+.036*(\s+\e)},#1) {\r};
    \fi
  }%
}
\newcommand{\srckey}[4]{%
  \fill[#3] (#1,#2-.08) rectangle (#1+.16,#2+.08);
  \node[anchor=west,font=\scriptsize,inner sep=0pt,text height=1.5ex,text depth=.25ex] at (#1+.22,#2) {#4};
}
\begin{tikzpicture}
\node[anchor=west,font=\footnotesize\bfseries,inner sep=0pt] at (0,0) {Real images};
\srcbar{-.40}{CSS-1}{11.2/srcVis,2.6/srcMed,17.2/srcDgm,17.2/srcOpe,17.2/srcRrd,17.2/srcUns,17.2/srcSid}
\srcbar{-.80}{CSS-2}{0.8/srcInc,20.5/srcVis,1.5/srcMed,20.5/srcDgm,20.5/srcOpe,13.6/srcRrd,5.8/srcUns,16.8/srcSid}
\srcbar{-1.20}{CSS-3}{13.93/srcInc,21.24/srcVis,21.24/srcMed,8.32/srcDgm,21.24/srcOpe,8.22/srcRrd,4.51/srcUns,1.30/srcSid}
\srcbar{-1.60}{CSS-4}{59.07/srcInc,29.28/srcVis,6.99/srcMed,0.20/srcDgm,2.63/srcOpe,1.22/srcRrd,0.61/srcUns}
\srckey{1}{-2.00}{srcInc}{Incidents1M}\srckey{3.45}{-2.00}{srcVis}{VisualNews}\srckey{5.9}{-2.00}{srcMed}{MEDIC}
\srckey{1}{-2.32}{srcDgm}{DGM4}\srckey{3.45}{-2.32}{srcOpe}{OpenFake}\srckey{5.9}{-2.32}{srcRrd}{RRDataset}
\srckey{1}{-2.64}{srcUns}{UnsafeBench}\srckey{3.45}{-2.64}{srcSid}{SID-Set}
\node[anchor=west,font=\footnotesize\bfseries,inner sep=0pt] at (0,-3.15) {Fake images};
\srcbar{-3.55}{CSS-1}{7.4/srcOur,50.0/srcOpe,23.4/srcRrd,9.6/srcUns,9.6/srcSid}
\srcbar{-3.95}{CSS-2}{8.8/srcOur,60.0/srcOpe,18.1/srcRrd,8.7/srcUns,4.4/srcSid}
\srcbar{-4.35}{CSS-3}{69.3/srcOur,15.3/srcOpe,10.1/srcRrd,4.8/srcUns,0.6/srcSid}
\srcbar{-4.75}{CSS-4}{87.9/srcOur,3.1/srcOpe,7.8/srcRrd,1.2/srcUns}
\srckey{1}{-5.15}{srcOur}{Our generations}\srckey{3.45}{-5.15}{srcOpe}{OpenFake}\srckey{5.9}{-5.15}{srcRrd}{RRDataset}
\srckey{1}{-5.47}{srcUns}{UnsafeBench}\srckey{3.45}{-5.47}{srcSid}{SID-Set}
\end{tikzpicture}
\caption{Image sources per CSS level. Bars are normalised: CSS-4 has 3K images per side, the other levels 12K. }
\label{fig:sources}
\end{figure}
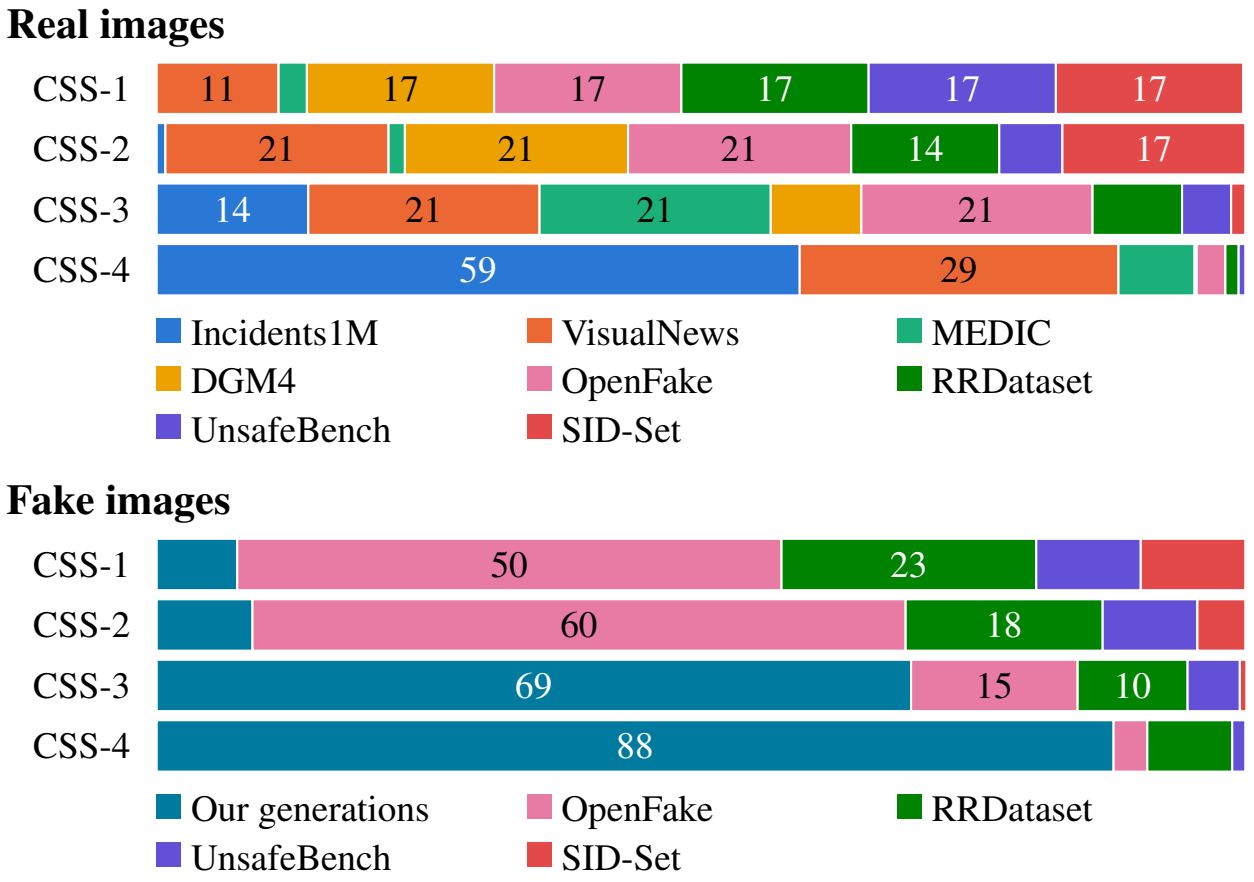

\subsection{Content-Aware Evaluation Metrics}
\label{sec:benchmark:metrics}

\label{sec:benchmark:metrics}
Standard metrics treat all errors equally, so we introduce content-aware metrics that weight per-level performance by misclassification harm. Given an image $x_i$, with a label $y_i\in\{0,1\}$ where $1$ is fake, and a CSS level $z_i\in\{1,\dots,K\}$, with $K=4$, we call $I_k$ the set of images at level $k$. A detector outputs a score $s_\theta(x_i)$, where a higher value means more likely fake, and predicts $\tilde y_i=\mathbf{1}[s_\theta(x_i)\ge\tau]$, with the threshold $\tau$ released by their authors (Sec.~D of the supplementary material). For a VLM, $s_\theta(x_i)=P(\text{fake})/(P(\text{fake})+P(\text{real}))$ from the logits of the first answer token, with $\tau=0.5$. On each level $k$ we measure the accuracy on real images, $R_k$, on fake images, $F_k$, and on all its images as
\begin{equation}
\mathrm{Acc}_k=\frac{1}{|I_k|}\sum_{i\in I_k}\mathbf{1}[\tilde y_i=y_i].
\end{equation}
We also measure $\mathrm{AUC}_k$, the probability that a fake image of level $k$ receives a higher score than a real image of the same level, which does not depend on $\tau$. 
We summarise per-level scores via their plain means, $\mathrm{Acc}$ and $\mathrm{mAUC}$, avoiding whole-set AUC where CSS-4, a quarter of other levels, would count little and images from different levels would be compared. Thus $\mathrm{Acc}$ and $\mathrm{mAUC}$ treat all levels alike. To reward detectors that remain reliable where errors are most harmful, we introduce content-aware accuracy and $\mathrm{AUC}$,
\begin{equation}
\mathrm{caAcc}=\sum_k w_k\,\mathrm{Acc}_k,\quad
\mathrm{caAUC}=\sum_k w_k\,\mathrm{AUC}_k,
\end{equation}
where the weights $w_k$ grow with the level. We know that an error at a higher level is worse, but not by how much, so we fix only the order of the weights. Among all weightings that respect this order, we take their centroid, known as the rank-order centroid weights \cite{barron_roc_weighting,CLAESSENS1991255}:
\begin{equation}
w_k=\frac1K\sum_{j=K-k+1}^{K}\frac1j,\qquad w=\tfrac{1}{48}(3,7,13,25).
\end{equation}
About half of the weight falls on graphic content (CSS-4), and the best detector under caAcc is the same for every increasing weighting (Sec.~E of the supplementary material). The content-aware score falls below the plain mean when a detector's per-level score decreases with the level, and rises above it when it increases.

\begin{table*}[t]
\centering
\caption{Performance comparison of 25 detectors and 7 VLMs on \NAME{}. Results are the mean over three different seeds. For each CSS level we report accuracy on real (R) and on fake (F) images. Acc and mAUC are the means of the four level accuracies and of the four level AUCs; caAcc and caAUC are the content-aware metrics, which weight the levels by sensitivity. Models are sorted by overall caAcc. The best overall values are  highlighted in bold and the second best are underlined.}
\label{tab:main_results}
\footnotesize
\setlength{\tabcolsep}{5.5pt}
\renewcommand{\arraystretch}{0.92}
\resizebox{\textwidth}{!}{%
\begin{tabular}{ll|rr|rr|rr|rr|rrrr}
\toprule
& & \multicolumn{2}{c|}{CSS-1} & \multicolumn{2}{c|}{CSS-2} & \multicolumn{2}{c|}{CSS-3} & \multicolumn{2}{c|}{CSS-4} & \multicolumn{4}{c}{Overall} \\
\cmidrule(lr){3-4} \cmidrule(lr){5-6} \cmidrule(lr){7-8} \cmidrule(lr){9-10} \cmidrule(lr){11-14}
Model & Venue & \multicolumn{1}{c}{R} & \multicolumn{1}{c|}{F} & \multicolumn{1}{c}{R} & \multicolumn{1}{c|}{F} & \multicolumn{1}{c}{R} & \multicolumn{1}{c|}{F} & \multicolumn{1}{c}{R} & \multicolumn{1}{c|}{F} & Acc & mAUC & caAcc & caAUC \\
\midrule
\multicolumn{14}{l}{\textit{Detectors}} \\
GAPL \cite{qin2026scaling} & CVPR 2026 & 81.9 & 84.3 & 84.6 & 85.5 & 85.6 & 83.7 & 82.3 & 77.8 & \textbf{83.2} & \underline{91.2} & \textbf{82.2} & \underline{90.2} \\
B-Free \cite{guillaro2025bias} & CVPR 2025 & 90.7 & 73.9 & 94.7 & 69.8 & 89.7 & 76.2 & 80.4 & 75.6 & \underline{81.4} & 86.9 & \underline{80.2} & 86.0 \\
CommFor \cite{Park_2025_CVPR} & CVPR 2025 & 98.2 & 65.6 & 98.8 & 61.0 & 99.0 & 64.1 & 98.9 & 56.4 & 80.2 & \textbf{93.8} & 79.3 & \textbf{93.3} \\
SPAI \cite{karageorgiou2025any} & CVPR 2025 & 72.7 & 79.4 & 75.4 & 76.1 & 78.8 & 80.7 & 82.6 & 73.7 & 77.4 & 85.1 & 78.1 & 86.0 \\
DRCT \cite{drct} & ICML 2024 & 89.9 & 65.8 & 92.7 & 61.0 & 91.7 & 60.2 & 78.6 & 61.9 & 75.2 & 84.7 & 73.2 & 82.6 \\
GramNet \cite{liu2020global} & CVPR 2020 & 67.6 & 57.9 & 74.9 & 56.7 & 83.5 & 52.4 & 89.5 & 46.4 & 66.1 & 75.5 & 67.3 & 79.2 \\
MoE-JEPA \cite{teglia2026unifying} & ECCVW 2026 & 98.3 & 35.3 & 99.0 & 28.7 & 99.8 & 25.9 & 99.8 & 31.6 & 64.8 & 80.9 & 64.7 & 83.8 \\
NPR \cite{tan2024rethinking} & CVPR 2024 & 75.0 & 32.0 & 83.0 & 29.6 & 88.3 & 25.5 & 93.4 & 26.7 & 56.7 & 63.0 & 58.2 & 65.8 \\
Effort \cite{effort} & ICML 2025 & 88.6 & 50.0 & 94.9 & 43.2 & 96.0 & 20.0 & 95.9 & 10.2 & 62.4 & 76.7 & 57.8 & 72.2 \\
CLIPDet \cite{cozzolino2024raising} & CVPRW 2024 & 71.0 & 42.0 & 85.6 & 22.9 & 84.2 & 25.6 & 74.2 & 38.6 & 55.5 & 64.3 & 55.7 & 63.7 \\
LGrad \cite{tan2023learning} & CVPR 2023 & 81.2 & 28.1 & 87.1 & 22.9 & 92.1 & 19.8 & 93.4 & 13.7 & 54.8 & 59.6 & 54.5 & 60.3 \\
C2P-CLIP \cite{tan2025c2p} & AAAI 2025 & 98.1 & 12.4 & 99.5 & 7.0 & 99.5 & 3.7 & 99.8 & 1.9 & 52.7 & 59.5 & 51.7 & 57.3 \\
PatchCraft \cite{zhong2023patchcraft} & arXiv 2023 & 75.8 & 31.7 & 80.5 & 33.1 & 77.1 & 29.1 & 76.6 & 21.6 & 53.2 & 58.4 & 51.6 & 55.6 \\
LNP \cite{liu2022detecting} & ECCV 2022 & 92.2 & 7.5 & 94.9 & 9.3 & 94.8 & 9.5 & 95.9 & 6.3 & 51.3 & 65.2 & 51.5 & 66.0 \\
CNNSpot \cite{wang2020cnn} & CVPR 2020 & 96.0 & 2.8 & 98.7 & 1.9 & 97.6 & 5.2 & 97.6 & 5.7 & 50.7 & 50.3 & 51.2 & 53.6 \\
PGC \cite{pgc} & ICML 2026 & 99.2 & 2.3 & 99.8 & 1.4 & 99.5 & 1.5 & 98.9 & 4.1 & 50.8 & 72.7 & 51.0 & 70.8 \\
SAFE \cite{li2025improving} & KDD 2025 & 96.2 & 0.7 & 97.2 & 0.7 & 98.8 & 0.8 & 98.2 & 5.2 & 49.7 & 46.7 & 50.6 & 50.3 \\
RINE \cite{koutlis2024leveraging} & ECCV 2024 & 97.6 & 7.1 & 98.9 & 6.6 & 97.7 & 4.4 & 95.7 & 2.8 & 51.3 & 65.3 & 50.4 & 64.1 \\
FatFormer \cite{liu2024forgeryaware} & CVPR 2024 & 95.7 & 6.0 & 98.3 & 4.3 & 98.8 & 2.1 & 98.5 & 1.2 & 50.6 & 53.6 & 50.3 & 54.5 \\
DGS-Net \cite{pmlr-v306-yan26h} & ICML 2026 & 97.4 & 4.0 & 98.5 & 3.2 & 99.5 & 0.8 & 99.0 & 0.4 & 50.3 & 57.9 & 50.0 & 57.3 \\
UnivFD \cite{ojha2023towards} & CVPR 2023 & 97.9 & 1.8 & 99.4 & 1.7 & 99.5 & 0.8 & 99.3 & 0.2 & 50.1 & 51.0 & 50.0 & 51.6 \\
DIRE \cite{wang2023dire} & ICCV 2023 & 4.3 & 97.4 & 2.0 & 97.7 & 1.3 & 97.9 & 1.9 & 98.4 & 50.1 & 49.7 & 50.0 & 48.5 \\
Fusing \cite{ju2022fusing} & ICIP 2022 & 98.7 & 0.5 & 99.6 & 0.3 & 99.5 & 0.3 & 99.7 & 0.4 & 49.9 & 51.2 & 50.0 & 47.6 \\
AIDE \cite{yan2025sanity} & ICLR 2025 & 95.9 & 2.1 & 98.3 & 1.8 & 99.2 & 0.9 & 99.4 & 0.5 & 49.8 & 53.0 & 49.9 & 52.2 \\
FreDect \cite{frank2020leveraging} & ICML 2020 & 82.3 & 13.8 & 87.1 & 12.2 & 88.0 & 10.3 & 88.3 & 6.4 & 48.5 & 41.4 & 48.2 & 37.8 \\
\midrule
\multicolumn{14}{l}{\textit{Vision-Language Models}} \\
Qwen3-VL-8B \cite{qwen3vl} &  & 89.8 & 53.0 & 94.7 & 55.3 & 96.2 & 49.4 & 96.1 & 68.5 & \textbf{75.4} & \underline{81.5} & \textbf{78.0} & \textbf{83.0} \\
Qwen3-VL-30B-A3B \cite{qwen3vl} &  & 93.9 & 47.8 & 97.0 & 46.0 & 97.9 & 43.2 & 98.3 & 54.1 & \underline{72.3} & \textbf{82.4} & \underline{73.7} & \textbf{83.0} \\
Qwen2.5-VL-32B \cite{qwen25vl} &  & 88.2 & 44.4 & 93.9 & 40.0 & 95.1 & 30.1 & 94.6 & 37.1 & 65.4 & 74.7 & 65.2 & \underline{73.6} \\
InternVL3.5-30B-A3B \cite{internvl35} &  & 76.2 & 46.5 & 89.4 & 33.1 & 90.6 & 25.1 & 83.2 & 52.9 & 62.1 & 71.7 & 63.9 & 73.4 \\
InternVL3-8B \cite{internvl3} &  & 81.5 & 38.6 & 91.8 & 29.6 & 94.4 & 14.3 & 90.9 & 26.6 & 58.5 & 67.0 & 57.9 & 67.2 \\
Qwen2.5-VL-7B \cite{qwen25vl} &  & 94.2 & 19.5 & 97.4 & 15.9 & 98.4 & 8.3 & 98.0 & 17.4 & 56.1 & 71.0 & 56.3 & 70.2 \\
Kimi-VL-A3B \cite{kimivl} &  & 87.0 & 21.2 & 93.7 & 17.6 & 93.7 & 6.5 & 85.6 & 7.2 & 51.6 & 47.6 & 49.2 & 42.6 \\
\bottomrule
\end{tabular}
}%
\end{table*}

\subsection{Results and analysis}
\label{sec:benchmark:results}
As shown in \cref{tab:main_results}, no detector saturates \NAME{}: the best accuracy is 83.2\% (GAPL) and the best mAUC is 93.8\% (CommFor). Only 8 of the 25 detectors reach an mAUC of at least 70\% and an accuracy of at least 60\%. We call them the selected detectors. By contrast, another 15 detectors stay within 5 points of chance accuracy, and most of them fail similarly as 11 of them label almost every image as real, keeping at least 90\% accuracy on reals and at most 15\% on fakes at every level. Conversely, DIRE is the only model that labels almost every image as fake.
More recent models perform differently: GAPL (CVPR 2026) is among the best, while DGS-Net (ICML 2026) reaches an mAUC of only 57.9\%. These results may reflect the heterogeneity of \NAME{} which, with more than 70 generators and 8 sources, exposes severe generalisation limitations even in such recent detectors. 
Weighting the levels by sensitivity leaves the top of the ranking unchanged, with CommFor, GAPL and B-Free as the first three detectors on both mAUC and caAUC, and GAPL, B-Free and CommFor on both Acc and caAcc. Further down, 15 of the 25 detectors change position between mAUC and caAUC. DRCT falls from fifth to sixth behind MoE-JEPA, Effort falls behind GramNet, and SPAI ties B-Free at 86.0\%. Because Acc and mAUC are plain means of the level scores, the gaps between caAcc and Acc and between caAUC and mAUC reflect how performance changes with the level. The accuracy gap between the unweighted and the weighted metrics stays within 2 points for every detector except Effort, whose caAcc is 4.6 points below its Acc and places it behind NPR. The gap also depends on the reals, since GramNet and NPR gain more than 1 point of caAcc while catching fewer fakes at CSS-4 than at CSS-1, as their accuracy on reals rises.

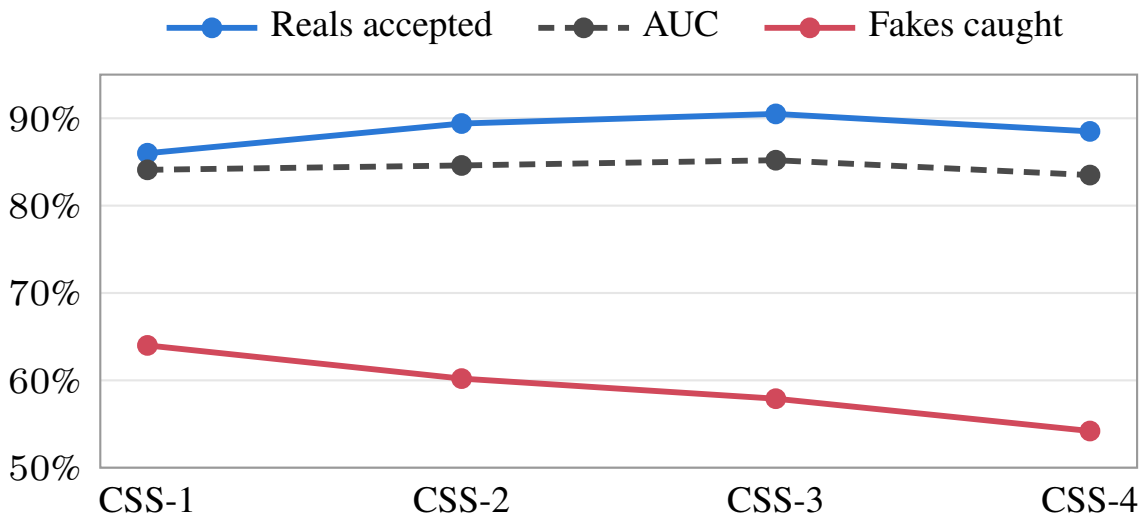
\begin{figure}[t]
\centering
\definecolor{lvF}{HTML}{D1495B}\definecolor{lvR}{HTML}{2A78D6}\definecolor{lvA}{HTML}{4A4A4A}
\begin{tikzpicture}
\begin{axis}[
  width=0.80\linewidth, height=2.6cm, scale only axis,
  xmin=0.85, xmax=4.15, ymin=50, ymax=95,
  xtick={1,2,3,4}, xticklabels={CSS-1,CSS-2,CSS-3,CSS-4},
  ytick={50,60,70,80,90}, yticklabel={\pgfmathprintnumber{\tick}\%},
  tick label style={font=\scriptsize}, ymajorgrids, grid style={black!10},
  axis line style={black!40}, tick style={draw=none}, clip=false,
  every axis plot/.append style={line width=1.1pt, mark=*, mark size=1.4pt},
  legend style={font=\scriptsize, draw=none, fill=none, at={(0.5,1.02)}, anchor=south, legend columns=3, /tikz/every even column/.append style={column sep=6pt}},
  legend cell align=left,
]
\addplot[lvR] coordinates {(1,86.0) (2,89.4) (3,90.5) (4,88.5)};
\addlegendentry{Reals accepted}
\addplot[lvA, densely dashed, mark options={solid}] coordinates {(1,84.1) (2,84.6) (3,85.2) (4,83.5)};
\addlegendentry{AUC}
\addplot[lvF] coordinates {(1,64.0) (2,60.2) (3,57.9) (4,54.2)};
\addlegendentry{Fakes caught}
\end{axis}
\end{tikzpicture}
\vspace{-6pt}
\caption{Percentage of fakes caught and of reals accepted, and AUC, at each CSS level, averaged over the eight selected detectors (mAUC~$\geq$~70 and Acc~$\geq$~60). As sensitivity increases, they catch fewer fakes and accept more reals while their AUC barely changes, so they lean towards the real verdict.}
\label{fig:levels}
\end{figure}

\paragraph{Performance Across CSS Levels.} Among the selected detectors, the amount of fakes caught decreases from 64.0\% at CSS-1 to 60.2\%, 57.9\% and 54.2\% at CSS-2, CSS-3 and CSS-4 (\cref{fig:teaser}). Furthermore, 20 of the 25 detectors catch fewer fakes at CSS-4 than at CSS-1. Effort has the largest drop, passing from 50.0\% to 10.2\%. GramNet and CommFor also lose more than 9 points, while B-Free is the only selected detector that catches more fakes at CSS-4 than at CSS-1. 
Accuracy on real images moves in the opposite direction, from 86.0\% to 88.5\% on average (\cref{fig:levels}), and 18 of the 25 detectors both catch fewer fakes and classify more images as real at CSS-4 than at CSS-1. As a result, this opposite trend offset the drop, and the total accuracy of the selected detectors only falls from 75.0\% to 71.4\%, showing that on more sensitive content the detectors lean towards the real verdict. 
However, misclassifying the fakes on sensitive content is the most expensive way for a detector to fail, in fact, by construction of the \textit{Content Sensitivity Scale}, a fake classified as real at CSS-4 does more harm than one accepted at CSS-1. A detector meant for news and crisis imagery should therefore be judged on the fakes it catches at the more sensitive levels.

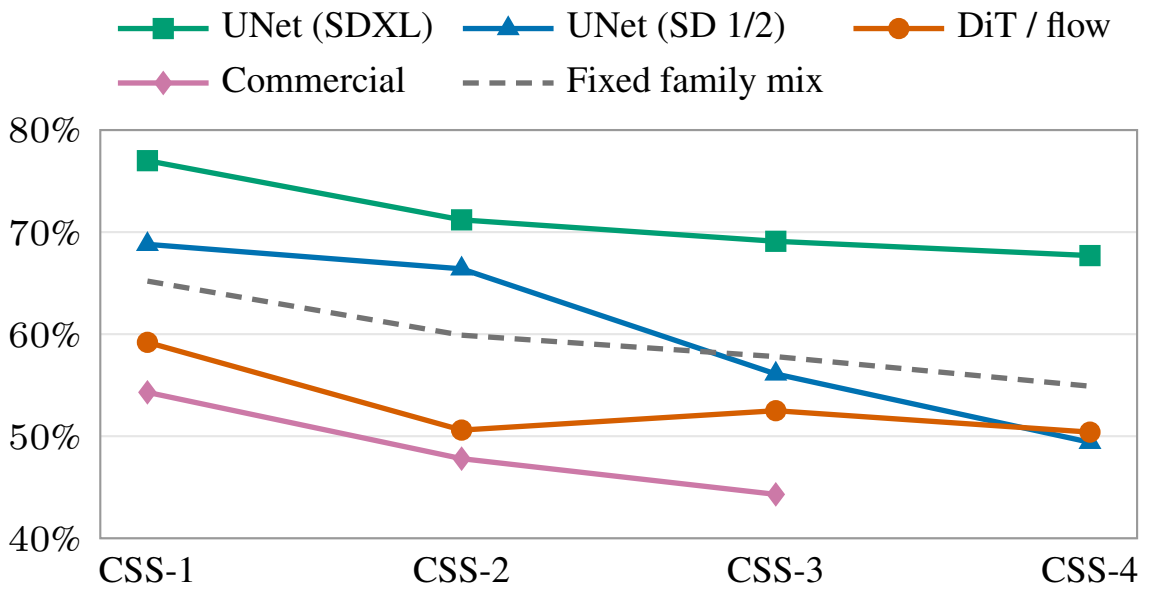
\begin{figure}[t]
\centering
\definecolor{fDiT}{HTML}{D55E00}\definecolor{fSDXL}{HTML}{009E73}\definecolor{fSD}{HTML}{0072B2}\definecolor{fCl}{HTML}{CC79A7}
\begin{tikzpicture}
\begin{axis}[
  width=0.80\linewidth, height=2.7cm, scale only axis,
  xmin=0.85, xmax=4.15, ymin=40, ymax=80,
  xtick={1,2,3,4}, xticklabels={CSS-1,CSS-2,CSS-3,CSS-4},
  ytick={40,50,60,70,80}, yticklabel={\pgfmathprintnumber{\tick}\%},
  tick label style={font=\scriptsize}, ymajorgrids, grid style={black!10},
  axis line style={black!40}, tick style={draw=none},
  every axis plot/.append style={line width=1.0pt, mark size=1.5pt},
  legend style={font=\scriptsize, draw=none, fill=none, at={(0.5,1.02)}, anchor=south, legend columns=3, /tikz/every even column/.append style={column sep=3pt}},
  legend cell align=left,
]
\addplot[fSDXL, mark=square*] coordinates {(1,77.0) (2,71.2) (3,69.1) (4,67.7)};
\addlegendentry{UNet (SDXL)}
\addplot[fSD, mark=triangle*] coordinates {(1,68.8) (2,66.4) (3,56.1) (4,49.4)};
\addlegendentry{UNet (SD 1/2)}
\addplot[fDiT, mark=*] coordinates {(1,59.2) (2,50.6) (3,52.5) (4,50.4)};
\addlegendentry{DiT / flow}
\addplot[fCl, mark=diamond*] coordinates {(1,54.3) (2,47.8) (3,44.3)};
\addlegendentry{Commercial}
\addplot[black!55, densely dashed, line width=1.0pt, mark=none] coordinates {(1,65.2) (2,59.9) (3,57.8) (4,54.9)};
\addlegendentry{Fixed family mix}
\end{axis}
\end{tikzpicture}
\vspace{-6pt}
\caption{Amount of fakes caught per generator family by the selected detectors. The dashed line reweights every level to the same family mix. Commercial models have only 13 fakes at CSS-4, which are not shown due to the not relevant size.}
\label{fig:families}
\end{figure}

\paragraph{Generator Analysis.} Due to the different sources of \NAME{}, in each CSS level, fake images are produced by different generators.
In this paragraph, we explore whether the generator mix may explain the different performance of the models on the different levels.
We group the test fakes of all sources, ours included, into families by generator architecture. We call \emph{commercial} the API-only generators whose architecture is not disclosed and fits no other family, such as DALL$\cdot$E~3, Midjourney and Imagen, all from OpenFake~\cite{livernoche2025openfake}. Fakes whose generator is unknown or mixed, such as the Lexica images of UnsafeBench, are kept apart from the architecture families. \cref{fig:families} shows the main architecture families, and the supplementary material reports every group.
DiT and flow models produce 26\% of the CSS-1 fakes and 70\% of the CSS-4 fakes, and together with commercial models they are the hardest to detect from CSS-1 to CSS-3 (\cref{fig:families}). At CSS-1, the selected detectors catch 59.2\% of the DiT and flow fakes and 54.3\% of the commercial fakes, against 68.8\% for SD 1/2 UNets and 77.0\% for SDXL UNets. At CSS-4, SD 1/2 UNets fall to 49.4\%, close to DiT and flow models at 50.4\%. 
The decrease, however, occurs with all families of generators. To test whether the different family mix of the levels explains the drop, we recompute the percentage of fakes caught at each level with the same family mix at every level, weighting each family by its proportion of the fakes over the four levels pooled. The drop from CSS-1 to CSS-4 remains, at 10.3 points against the 9.8 observed (dashed line in \cref{fig:families}).
The generator mix therefore does not explain the drop: with the same mix at every level the drop is even slightly larger, and each main family has fewer fakes caught from CSS-1 to CSS-4. Detectors thus become less reliable on sensitive content whatever generator produced the fake, which points to the depicted content rather than to the generation pipeline.

\paragraph{VLMs.} Without any finetuning for this task, Qwen3-VL-8B and Qwen3-VL-30B-A3B reach a caAUC of 83.0, between MoE-JEPA and DRCT. Still, no VLM exceeds an accuracy of 75.4\%, since all of them classify most images as real and miss many fakes. All 7 VLMs catch fewer fakes at CSS-3 than at CSS-1, and interestingly, all 7 catch more at CSS-4 than at CSS-3. The three most recent models, Qwen3-VL-8B, Qwen3-VL-30B-A3B and InternVL3.5-30B-A3B, behave opposite to the detectors and catch more fakes at CSS-4 than at CSS-1, led by Qwen3-VL-8B (53.0\% to 68.5\%, with 96.1\% accuracy on reals at CSS-4). The three older models, Qwen2.5-VL-7B, Qwen2.5-VL-32B and InternVL3-8B, follow the detectors and catch fewer fakes at CSS-4 than at CSS-1. Kimi-VL-A3B does not work on \NAME{} at all, with an mAUC of 47.6, below the 50 of a random guess. As a result, Qwen3-VL-8B has the largest gain from Acc to caAcc among all 32 models (75.4 to 78.0), and its caAcc is close to that of SPAI (78.1). Interestingly, it is also more accurate than larger models, such as Qwen3-VL-30B-A3B (caAcc 73.7) and Qwen2.5-VL-32B (65.2). Qwen3-VL-8B is also one of the annotation proposers, so this result should be read with care; InternVL3-8B, the other proposer we benchmark, catches fewer fakes at CSS-4 than at CSS-1 (38.6\% to 26.6\%).

%% file: sec/5_human_validation_short.tex
\section{Expert Evaluation of the Automatic Annotation}
\label{sec:human}
\label{sec:dataset:human}

We conducted an expert evaluation to validate the automatic CSS annotations of the dataset. The evaluation answers the question: \textit{can the automatic annotation substitute the manual annotation?} We performed a preliminary study with three experts, followed by the main study in which sixteen experts participated, in accordance with ethic guidelines (Sec.~F of the Supplementary Materials).

\paragraph{Method} In both the preliminary and main study, we collected two batches of images randomly sampled from the dataset without replacement: one to measure agreement between experts and the other to test the experiment hypothesis. Before proceeding to the main study, participants read and signed a consent form describing the study goals and the content they would be asked to score. For each participant, we first collected background and demographic data, and then let them annotate the images. We provided each participant with a detailed description of the CSS scores, the same as that provided to the automatic annotators.
Participants scored the same set of images, presented in randomised order. If a participant gave two or more scores for an image, we dropped their annotation for that image. Participants were unaware that the two batches of images had been randomly mixed in the set to annotate. In the preliminary study with three participants, we sampled 80 images to measure agreement and 203 to test the accuracy of the automatic annotation.
We used the preliminary study to test the procedure and refine the main study hypothesis. The preliminary study showed moderate agreement among participants, with Krippendorff's $\alpha$ (ordinal metric differences) of 0.85~\cite {krippendorff2011computing}. Although the automatic annotation scored low accuracy against the participants' majority vote (65.5\%), it achieved a high \textit{within-one} accuracy (the proportion of scores at most one score away from the majority vote) of 94.6\%. The high within-one accuracy, coupled with the low accuracy and moderate human agreement, suggests that the criterion for accepting or rejecting an automatic annotator should account for the capability of the automatic annotator to align with human judgement, moderated by inter-human agreement. For this reason, we adopted the Alternative Annotator Test (alt-test)~\cite{calderon2025alternative} as the procedure for the main study. The alt-test tests whether the \textit{advantage probability} of the automatic annotator exceeds that of the majority of human annotators, showing that automatic annotation offers a better alternative to recruiting human annotators, after accounting for cost-benefit and efficiency advantages. We set the negative Mean Absolute Error (MAE) as the \textit{alignment scoring function}, given the ordinal nature of the CSS scores~\cite{gaudette2009evaluation}, and the assumption that higher values of the score indicate a better alignment between the automatic annotator and the human annotators~\cite{calderon2025alternative}. 
Since the task requires trusted experts familiar with current events, we set $\epsilon = 0.2$, the value recommended for expert annotators~\cite{calderon2025alternative}. The main study comprised 300 images, 80 to measure agreement and 220 for the alt-test, above the 100 instances recommended for $\epsilon = 0.2$~\cite{calderon2025alternative}.

\begin{figure}[t]
\centering
\includegraphics[width=\columnwidth]{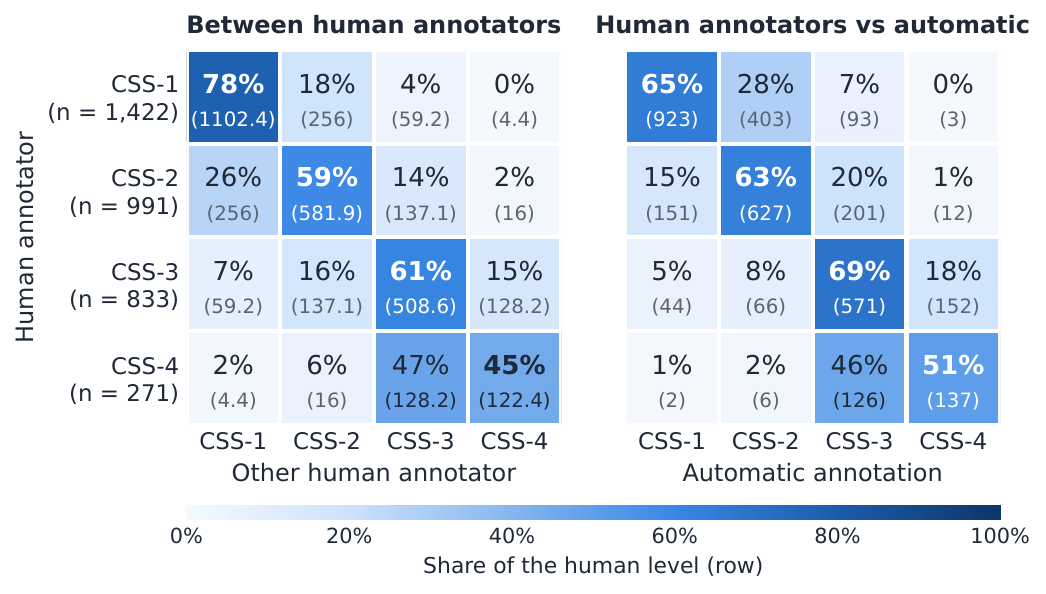}
\caption{Row-normalised confusion matrices on the 220 main-validation images (16 annotators, 3,517 labels); counts in brackets. Left: pairs of human annotators (as in Krippendorff's coincidence matrix, pairs weighted $1/(m-1)$ for $m$ annotators per image). Right: each annotator against the automatic annotation.}
\label{fig:confusion}
\end{figure}

\paragraph{Results} Sixteen experts took part in the main study. Most participants were between 25 and 34 years of age ($n=12$), and the rest were between 18 and 24 ($n=4$). Of the sixteen participants, two were female, and fourteen were male. All held at least a bachelor's degree and followed the news daily ($n=7$) or weekly ($n=8$); only one followed the news rarely. None reported professional exposure to distressing content. We assess the automatic annotation with the alt-test~\cite{calderon2025alternative}. 
For each annotator $j$, left out in turn, the alt-test compares the probability $\rho^{f}_{j}$ that the automatic annotation is at least as aligned with the remaining annotators as $j$ with the corresponding probability $\rho^{h}_{j}$ for $j$, testing $H_{0,j}\colon \rho^{f}_{j} \le \rho^{h}_{j} - \varepsilon$ with a one-sided paired $t$-test and Benjamini--Yekutieli correction ($q = 0.05$). The automatic annotation passes if $H_{0,j}$ is rejected for at least half of the annotators (winning rate $\omega \ge 0.5$).

Our automatic annotation passes the alt-test with a \textit{winning rate} $\omega = 0.94$.
The null hypothesis is rejected for fifteen of the sixteen annotators, with an average \textit{advantage probability} of 0.80 and a standard deviation of 0.02 (see Sec.~F of the Supplementary Material for additional details). Additionally, agreement among the human annotators is moderate (Krippendorff's $\alpha = 0.75$, ordinal, computed on the held-out set of 80 images), which provides even stronger evidence for the validity of the automatic annotation, as high disagreement should make it harder for the automatic annotation to pass the test~\cite{calderon2025alternative}. Figure~\ref{fig:confusion} shows where the disagreements lie. Both humans and the automatic annotation most often confuse adjacent levels, especially CSS-4 with CSS-3 (47\% and 46\% of the CSS-4 labels, respectively), while the main difference is that the automatic annotation moves more CSS-1 images to CSS-2 (28\% against 18\%). Overall, despite the disagreement between pairs of experts, the automatic annotation closely reproduces the pattern of agreement and disagreement observed among the experts themselves. Taken together, these results show that the automatic annotation is statistically no worse than fifteen of the sixteen experts within the margin $\epsilon = 0.2$. The CSS labels the automatic pipeline assigns to the \NAME{} dataset can therefore be used, with the same confidence as a single expert annotator's labels, to stratify the benchmark by content sensitivity.

%% file: sec/5_conclusion.tex
\section{Conclusion}
\label{sec:conclusion}
In this work, we asked whether AI-generated image detectors fail more often when content becomes more sensitive. To answer this question, we introduced the \textit{Content Sensitivity Scale}: based on fact-checking criteria, content policies and studies of media exposure\textcolor{blue}{,} it ranks images into four levels by the harm a wrong authenticity verdict would cause. 
On this scale we built \NAME{}, a benchmark of 78K real and fake images scored following the CSS. 
We labelled it with an automatic annotation pipeline we designed, with three VLM proposers and an LLM aggregator, which a study with 16 experts validated as an alternative to human annotators. We also introduced content-aware accuracy and AUC, which weight each level by its sensitivity. Benchmarking 25 detectors and 7 VLMs, we found that detectors do fail more often on sensitive content. The eight best detectors catch fewer fakes as sensitivity grows, even with the same generator mix at every level and with compression ruled out, which points to the depicted content as the cause. They are therefore least reliable exactly when they must tell whether a scene of violence or disaster really happened. We argue that detectors should be judged also on what an image depicts, so that they are evaluated where the truth of an image matters most. Future work can adapt detection thresholds to sensitive content, extend the scale to videos and edited images, and enlarge the graphic level.